\documentclass[11pt,letterpaper]{article}
\usepackage[margin=0.95in,top=0.80in,bottom=0.85in]{geometry}
\usepackage{amsmath,amssymb}
\usepackage{graphicx}
\usepackage{booktabs,tabularx,array}
\usepackage[font=small,labelfont=bf]{caption}
\usepackage{microtype}
\usepackage{placeins,float}
\usepackage{fancyhdr}
\usepackage[hidelinks]{hyperref}
\hypersetup{pdftitle={Sphota-Kosh: Multilingual Byte-Level BPE for Smaller Language Models},pdfauthor={Parshva Runwal, Durga Sankari S, Lakshya Saini, Sandeep Singh, Siddharth Panwar},pdfsubject={Mannas AI Technical Report}}
\title{\vspace{-0.45in}\textbf{Sphota-Kosh: Multilingual Byte-Level BPE\\for Smaller Language Models}}
\author{Parshva Runwal \quad Durga Sankari S \quad Lakshya Saini\\[3pt]
Sandeep Singh \quad Siddharth Panwar\\[6pt]
\normalsize Mannas AI}
\date{\small Technical Report \enspace\textbar\enspace December 2026}
\begin{document}
\maketitle
\thispagestyle{plain}

\begin{abstract}
Existing multilingual tokenizers often struggle to balance vocabulary size and tokenization efficiency across Indic languages, international text, and code. We introduce \textbf{Sphota-Kosh}, a multilingual byte-level byte-pair encoding (BPE) tokenizer designed for smaller language models. Starting from the Mistral-Nemo tokenizer, we prune its vocabulary and extend it with new merges learned from native-script Indic text, while preserving its original pre-tokenizer and decoder. With a vocabulary of 144,000 entries, Sphota-Kosh achieves a mean fertility of 2.208 tokens per whitespace-delimited word across 14 Indic languages on FLORES-200 devtest, approximately 1.5\% above EKA-1 (2.175) with 43.75\% fewer vocabulary entries. Across 10 international languages, its mean fertility of 7.326 remains close to Mistral-Nemo (7.304), and code tokenization is identical to the base tokenizer in the evaluated Stack Smol subset. Sphota-Kosh uses standard byte-level BPE without a separate text transformation and achieves exact round-trip reconstruction on every evaluated input. These results demonstrate a practical trade-off between multilingual fertility and vocabulary size.
\end{abstract}

\section{Introduction}
Multilingual tokenization is particularly consequential for small language models: a larger vocabulary can reduce sequence length, but increases the parameter budget allocated to token embeddings and the output head. Existing tokenizers illustrate the difficulty of simultaneously obtaining compact Indic, international, and code representations. We therefore compare both large-vocabulary alternatives (EKA-1 and Sarvam) and smaller ones (Lumma and NandiBERT).

For vocabulary size $V$ and embedding width $d$, the input embedding and output head together require
\begin{equation}
P_{\mathrm{vocab}} =
\begin{cases}
Vd, & \text{tied weights},\\
2Vd, & \text{untied weights}.
\end{cases}
\label{eq:params}
\end{equation}
Ignoring biases, at $d=1{,}024$, the tied parameter counts for the two vocabulary budgets are
\begin{align*}
P_{144\mathrm{K}} &= 144{,}000 \times 1{,}024 \approx 147.5\ \text{million},\\
P_{262\mathrm{K}} &= 262{,}144 \times 1{,}024 \approx 268.4\ \text{million}.
\end{align*}
This is a saving of approximately 121 million weights for tied embeddings, or twice that for untied embeddings.

Sphota-Kosh aims to reduce the vocabulary parameter cost without imposing a substantial sequence-length penalty on international text and code. We select a 144K vocabulary budget and investigate which existing pieces to retain and where new BPE merges~\cite{sennrich2016} are most useful.

\section{Tokenizer Design}
\label{sec:method}
\paragraph{Base and pruning} We used Mistral-Nemo Base 2407~\cite{nemo} because it already works well on English, international text and code at our scale. We protected the byte alphabet, special and added tokens, single characters, complete Indic and Arabic pieces, and pieces we saw on FLORES dev and the original code sample. We removed the highest-ID unprotected leaf at each step, so every surviving merge kept the pieces it depended on. We then compacted the IDs and kept them fixed during extension.

\paragraph{Continued BPE} Following byte-pair encoding~\cite{sennrich2016}, once we had the trimmed vocabulary, we used it to tokenize spans from the training text. We counted adjacent pairs, giving repeated sequences more weight, and selected the most frequent eligible pair for each language in turn. We broke ties lexicographically, skipped pieces that already existed, and updated the counts before choosing the next merge. We appended the new rules to Mistral-Nemo's surviving rules and kept its original pre-tokenizer and decoder. This means new merges still stop at the same span boundaries.

\paragraph{Merge allocation} We gave each language in the 14-Indic group (Table~\ref{tab:allocation}) a quota so that high-volume languages would not consume the budget. The quota determines which language proposes a merge; once we add the rule, any language can use it.

\begin{table}[!htbp]
\centering
\caption{New BPE merge quotas for the 14 Indic languages. The pruned base has 112,019 vocabulary entries; 31,981 new merges give a final vocabulary of 144,000.}
\label{tab:allocation}
\begin{tabular}{lr@{\hspace{1.2cm}}lr}
\toprule
\textbf{Language} & \textbf{Merges} & \textbf{Language} & \textbf{Merges} \\
\midrule
Assamese & 1,159 & Marathi & 2,453 \\
Bengali & 3,240 & Nepali & 882 \\
Gujarati & 3,190 & Odia & 1,070 \\
Hindi & 2,051 & Punjabi & 1,129 \\
Kannada & 3,312 & Sinhala & 2,043 \\
Malayalam & 3,690 & Tamil & 3,376 \\
Telugu & 3,374 & Urdu & 1,012 \\
\midrule
\textbf{Pruned base} & \textbf{112,019} & \textbf{Total new merges} & \textbf{31,981} \\
\bottomrule
\end{tabular}
\end{table}

\FloatBarrier

\section{Experimental Setup}
\label{sec:setup}
\subsection{Training data and sequence selection}
Training corpus. We collected native-script text from 1,511 shards across the verified, unverified and synthetic partitions of Sangraha~\cite{sangraha}. For Sinhala, we used the November 2023 Wikipedia snapshot. We normalized the text by trimming whitespace and applying Unicode NFC, then filtered it by line length and target-script coverage. We also removed duplicates within Sangraha and checked both FLORES splits for exact matches and shared eight-word sequences.

Sequence selection. To limit the number of sequences used for merge selection, we counted the frequency of each multi-token sequence within a pre-tokenizer span. We retained the 300,000 most frequent sequence types independently for each Sangraha language, weighted by their occurrence counts. Sinhala's available set was smaller than this limit, so we retained it in full. This selection retained 93.8\% of the weighted sequence occurrences while excluding the rarest types. We used international text and code to guide the pruning of Mistral-Nemo, but only native-script Indic text was used to learn new merges.

\subsection{Evaluation protocol}
We evaluate Sphota-Kosh on the FLORES-200 devtest split~\cite{flores}. The 14-Indic group comprises the languages listed in Table~\ref{tab:allocation}; the 10-International group comprises English, Spanish, Portuguese, Indonesian, Vietnamese, Swahili, Arabic, Simplified Chinese, Japanese, and Korean. We evaluate the tokenizers from Mistral-Nemo~\cite{nemo}, Gnani Evon v3.3~\cite{gnani}, Sarvam 30B~\cite{sarvam}, EKA-1~\cite{eka}, Lumma 0.6B~\cite{lumma}, and NandiBERT 150M~\cite{nandi}, and report two Indic Shift variants separately because they apply a reversible transformation.

For a language $\ell$ with examples $\mathcal{D}_\ell$, tokenizer $\tau$, and whitespace-delimited word count $w(x)$, we define fertility as
\begin{equation}
F_\ell(\tau) =
\frac{\sum_{x\in\mathcal{D}_\ell}|\tau(x)|}
     {\sum_{x\in\mathcal{D}_\ell} w(x)}.
\label{eq:fertility}
\end{equation}
For language group $G$, we report the macro-average $\bar F_G=|G|^{-1}\sum_{\ell\in G} F_\ell$. Each language has equal weight; lower values indicate fewer tokens for the same text.
For code, we used Stack Smol~\cite{stacksmol} and measured tokens per KiB of UTF-8 text, since word boundaries are less meaningful for programming languages. We left the files unchanged and held out separate repositories across all six programming languages.

To evaluate the tokenizer independently, we encoded raw inputs without adding wrappers or special tokens. Unicode NFC normalization was applied to the training data only; Sphota-Kosh does not normalize text at inference time. We also tested round-trip fidelity by encoding and decoding each input, counting any output that differed from the original text as a failure.

\section{Aggregate Results}
\label{sec:aggregate}
Table~\ref{tab:aggregate} summarizes multilingual fertility, code efficiency, and round-trip failures.
\begin{table}[!htbp]
\centering
\caption{Mean fertility on FLORES-200 devtest and code tokenization on Stack Smol. Code is measured in tokens per KiB; RT is the number of inputs that fail exact round-trip reconstruction. Lower fertility, code token count, and RT are better; vocabulary size is a budget trade-off. Indic Shift is separated because it applies a reversible text transformation.}
\label{tab:aggregate}
\small
\setlength{\tabcolsep}{5pt}
\begin{tabular}{lrrrrr}
\toprule
\textbf{Tokenizer} & \textbf{Vocab. (K)} & \textbf{14-Indic} & \textbf{10-Intl.} & \textbf{Code} & \textbf{RT} \\
\midrule
\textbf{Sphota-Kosh} & \textbf{144.0} & \textbf{2.208} & \textbf{7.326} & \textbf{267.18} & \textbf{0} \\
Gnani Evon v3.3 & 163.1 & 4.148 & 7.304 & 267.18 & 0 \\
Sarvam 30B & 262.1 & 3.136 & 14.798 & 300.01 & 0 \\
EKA-1 & 256.0 & 2.175 & 9.764 & 272.03 & 5 \\
Lumma 0.6B & 131.1 & 2.466 & 9.466 & 270.92 & 2,283 \\
NandiBERT 150M & 100.4 & 2.992 & 11.812 & 282.49 & 2,283 \\
Mistral-Nemo & 131.1 & 5.373 & 7.304 & 267.18 & 0 \\
\midrule
\multicolumn{6}{l}{\textit{Tokenizers with reversible text transformation}} \\
Indic Shift 131K & 131.1 & 1.921 & 8.193 & 265.47 & 0 \\
Indic Shift 262K & 262.1 & 1.700 & 7.426 & 253.61 & 0 \\
\bottomrule
\end{tabular}
\end{table}

Comparative analysis. Among the standard tokenizers evaluated, EKA-1 achieves the lowest 14-Indic mean fertility at 2.175. Sphota-Kosh comes close at 2.208, despite using approximately 44\% fewer vocabulary entries. It also achieves lower 14-Indic fertility than Gnani and Sarvam, as well as Lumma and NandiBERT.

The international results show a different pattern. Sphota-Kosh's 10-International mean of 7.326 is close to Mistral-Nemo and Gnani, both at 7.304. It is substantially lower than EKA-1, Sarvam, Lumma and NandiBERT. Code tokenization is identical to Mistral-Nemo at 267.18 tokens per KiB. Overall, Sphota-Kosh combines near-leading Indic fertility with international and code efficiency close to its starting tokenizer, without any observed round-trip failures.
\FloatBarrier

\section{Language-Level Results}
\label{sec:language}
\begin{figure}[!htbp]
\centering
\includegraphics[width=0.99\linewidth]{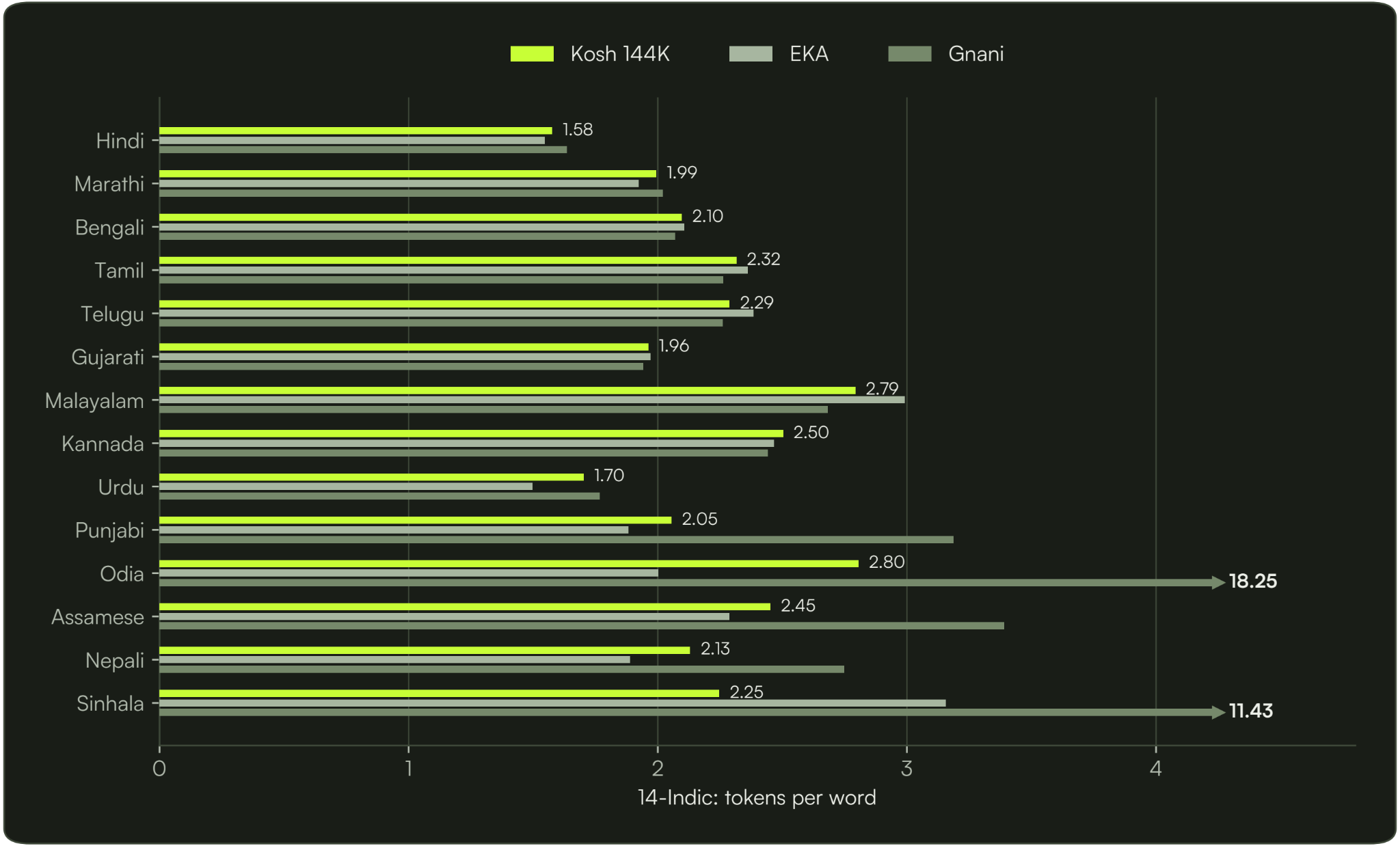}
\caption{We compare Sphota-Kosh with EKA-1, which has the lowest 14-Indic mean among the standard tokenizers we tested, and Gnani, which stays close to Mistral-Nemo on international text and code. The bars show where those averages hide differences: Sphota-Kosh gains most over Gnani in Odia and Sinhala, but EKA-1 still leads Sphota-Kosh in Odia. Arrows give the full values of truncated bars.}
\label{fig:indic}
\end{figure}

\begin{figure}[!htbp]
\centering
\includegraphics[width=0.94\linewidth]{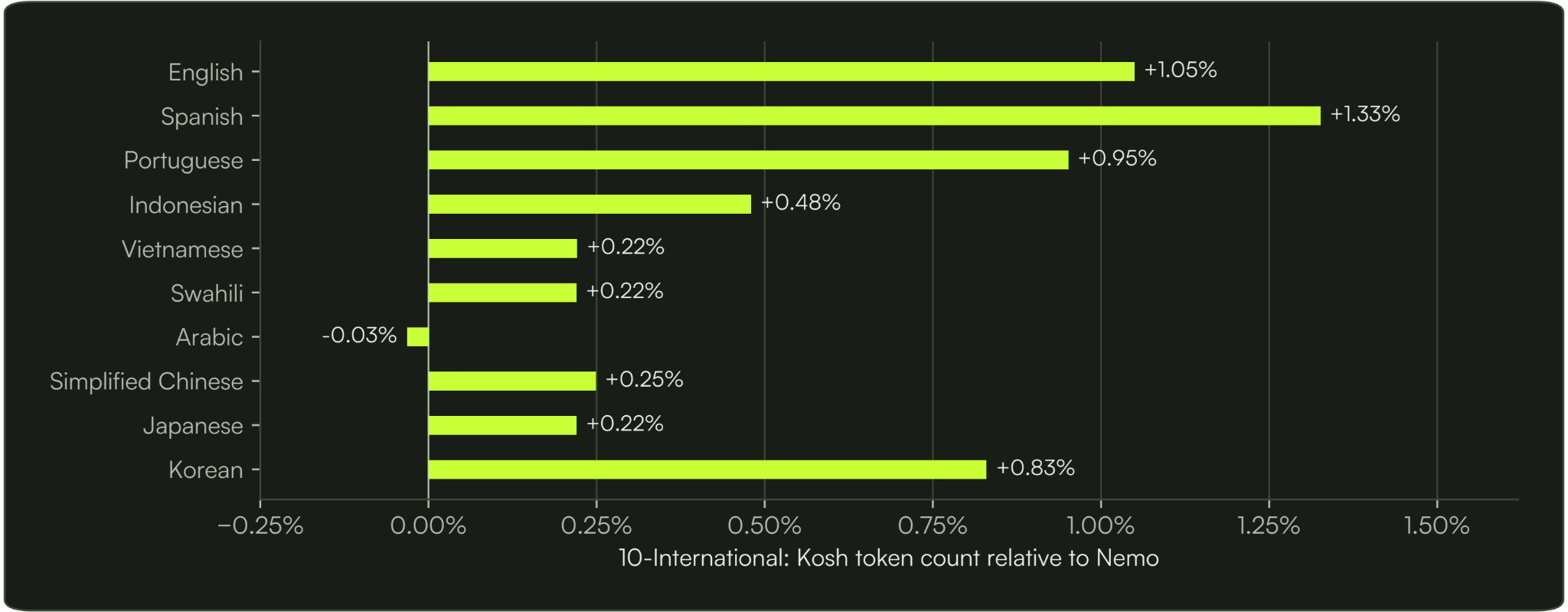}
\caption{We use Mistral-Nemo as the baseline because it is the tokenizer we started from. This checks whether our Indic gains made the same international inputs more expensive. All ten languages stayed within 1.4\% of Mistral-Nemo's token count; a bar to the right of zero means Sphota-Kosh used more tokens.}
\label{fig:international}
\end{figure}

We examine whether the lower 14-Indic average reflects broad gains or a few large differences (Figure~\ref{fig:indic}), and whether these gains come at the expense of international tokenization (Figure~\ref{fig:international}). This distinction matters for a multilingual model: an overall average can improve even when some of the languages it serves get more expensive to tokenize.

\subsection{Indic languages}

The gain over the base is broad. Sphota-Kosh used fewer tokens than Nemo in every language in 14-Indic. The gains were especially large in Odia and Sinhala, but we also saw substantial reductions in Gujarati, Malayalam and Telugu. Urdu changed much less. This matters because the improvement in the group mean is not just the result of adding coverage where Mistral-Nemo had its two largest gaps.

The comparison with Gnani is mixed. Odia and Sinhala account for much of the gap, so we checked the remaining languages separately. Excluding those two, Sphota-Kosh still used about 9\% fewer tokens per word on average. Gains in Punjabi, Assamese and Nepali helped offset the languages where Gnani was slightly more compact.

Sphota-Kosh approaches EKA-1 with a much smaller vocabulary. Our 14-Indic mean is approximately 1.5\% higher than EKA-1's, despite using about 44\% fewer vocabulary entries. Sphota-Kosh used fewer tokens in six languages, including Sinhala, Malayalam and Telugu. EKA-1 remained more compact in Odia, Urdu and Nepali. What makes the result useful for a smaller multilingual model is the combination: we kept 14-Indic close to EKA-1 while using fewer tokens on 10-International and code, and fewer embedding weights at the same model width.
\FloatBarrier
\subsection{International languages}

We expected pruning the original vocabulary to increase token counts across international languages, since removing existing merges could make some text sequences less compact.

The changes were small across the group, not just on average. Spanish and English showed the largest increases, while Arabic was essentially unchanged. Chinese and Japanese had the highest absolute fertility because the benchmark counts whitespace-delimited words. On the same examples, however, both stayed very close to Mistral-Nemo. The paired comparison is the useful one here: it tests whether Sphota-Kosh needs more tokens to encode the same text, without comparing what a whitespace-delimited word means across scripts.
\FloatBarrier
\subsection{Cross-tokenizer comparisons}
\paragraph{Cross-tokenizer patterns} EKA-1 gets slightly better 14-Indic fertility, but its 10-International mean is higher than Mistral-Nemo's, even though it uses fewer tokens in Indonesian and Swahili. Gnani stays much closer to Mistral-Nemo on the international set. Compared with Gnani, Sphota-Kosh's advantage is in wider Indic coverage rather than international compression. Indic Shift reaches lower 14-Indic fertility still, but that improvement does not carry uniformly to 10-International. We describe Sphota-Kosh in terms of balance because the ranking changes with what we measure.

\begin{figure}[!htbp]
\centering
\includegraphics[width=0.99\linewidth]{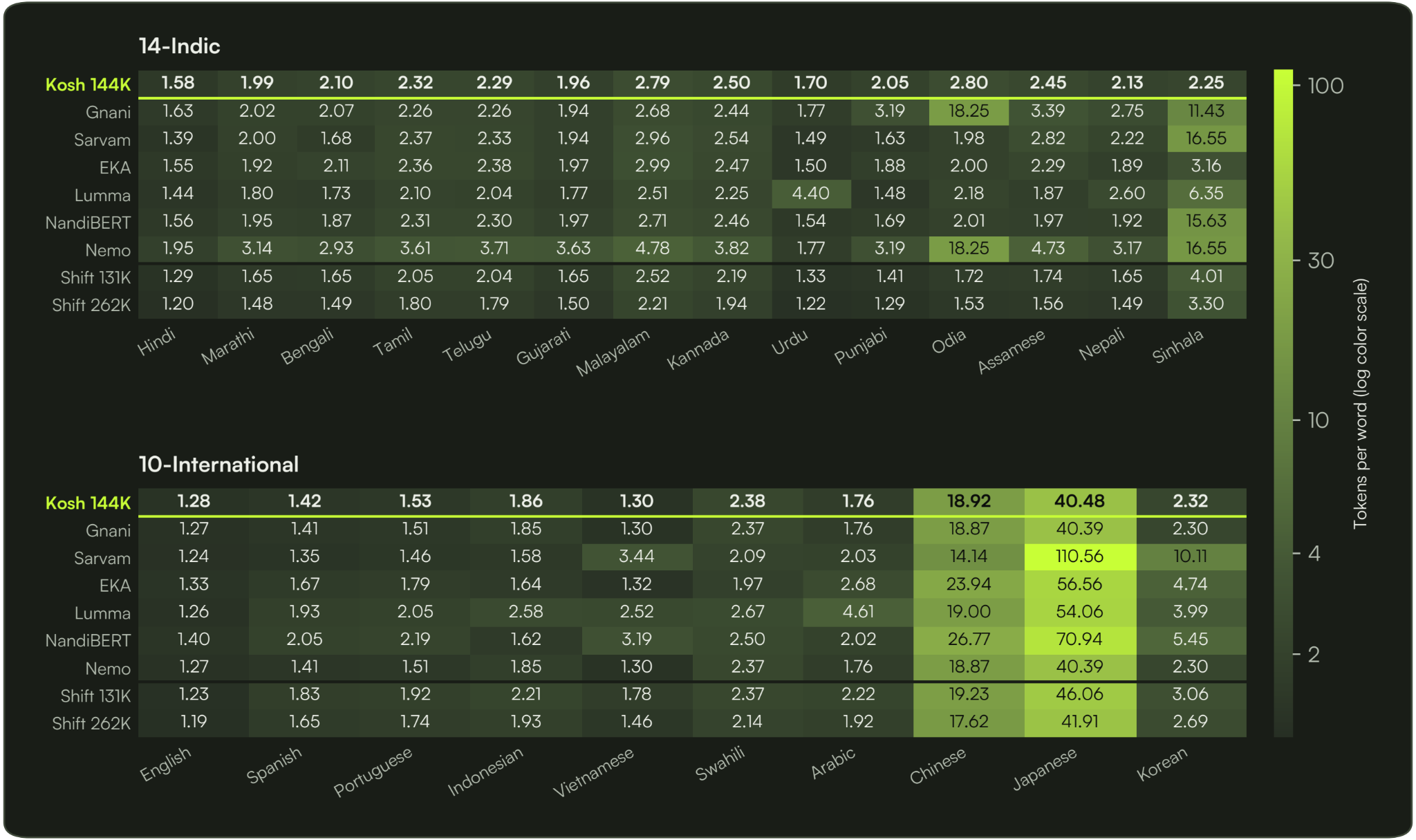}
\caption{We compare all tokenizers to see what the means hide. Sphota-Kosh lowers fertility versus Nemo throughout 14-Indic and stays close on 10-International. Cells show FLORES-200 devtest tokens per whitespace-delimited word (log scale; brighter means more). We compare within languages because whitespace is not an equivalent word boundary across scripts.}
\label{fig:heatmap}
\end{figure}

\paragraph{Overall balance} Figure~\ref{fig:heatmap} shows that Sphota-Kosh improves on Mistral-Nemo in every 14-Indic language while staying within 1.4\% of its token count in every 10-International language. Gnani matches Mistral-Nemo on the international set but has higher 14-Indic fertility. EKA-1 achieves a lower 14-Indic mean, but has a higher 10-International mean. Sphota-Kosh's strength is the combination of broad Indic gains and international performance close to its starting tokenizer.
\FloatBarrier

\section{Tokenizer Runtime}
\label{sec:runtime}
We benchmarked tokenization on FLORES-200 devtest and Stack Smol subsets using Hugging Face Tokenizers 0.23.3 or indicdddf-shift 1.0.0, on one AMD EPYC 9575F logical CPU. We disabled tokenizer parallelism (\texttt{TOKENIZERS\_PARALLELISM=false}) and set \texttt{RAYON\_NUM\_THREADS=1}. We used warmed batches of 32 examples and report the median of five fresh processes. Throughput is computed using the original UTF-8 input bytes, including the Indic Shift transform in both directions. The text throughput results are in Table~\ref{tab:runtime}.
\begin{table}[!htbp]
\centering
\caption{Median text throughput (MiB/s) on identical timed subsets of FLORES-200 devtest. Higher is better. The measurement protocol is described in Section~\ref{sec:runtime}.}
\label{tab:runtime}
\begin{tabular}{lrrr}
\toprule
\textbf{Tokenizer} & \textbf{Vocab. (K)} & \textbf{Text encode} & \textbf{Text decode} \\
\midrule
\textbf{Sphota-Kosh} & \textbf{144.0} & \textbf{8.67} & \textbf{55.83} \\
Gnani Evon v3.3 & 163.1 & 8.63 & 45.54 \\
Sarvam 30B & 262.1 & 9.11 & 26.99 \\
EKA-1 & 256.0 & 4.80 & 31.00 \\
Lumma 0.6B & 131.1 & 7.18 & 49.93 \\
NandiBERT 150M & 100.4 & 7.17 & 48.25 \\
Mistral-Nemo & 131.1 & 7.43 & 40.52 \\
\midrule
Indic Shift 131K & 131.1 & 7.26 & 12.79 \\
Indic Shift 262K & 262.1 & 6.88 & 13.00 \\
\bottomrule
\end{tabular}
\end{table}

We measured encoding and decoding separately because shorter token sequences do not necessarily make either operation faster. Sphota-Kosh encoded text close to the fastest tokenizer, Sarvam, and led on text decoding, with over four times the throughput of either Indic Shift reference. These comparisons do not isolate the cost of the transform or measure model-serving latency.

EKA-1's encoder ran at 4.80 MiB/s, compared with 8.67 MiB/s for Sphota-Kosh. This difference may reflect several aspects of the tokenizer implementation, including its Unigram algorithm, normalization and caching behavior. We did not isolate the contribution of each factor in this benchmark.

Sphota-Kosh uses BPE with pre-tokenization, which splits text into shorter spans before applying merges. This allows recurring spans to reuse cached results. In the measured version of Hugging Face Tokenizers, the Unigram cache only stores inputs shorter than 256 bytes. After normalization, 441 of the 672 timed lines exceeded that length and could not be cached as whole lines.
\section{Conclusion}
Our comparison highlights the difficulty of balancing vocabulary size and tokenization efficiency across Indic languages, international text and code. Some existing tokenizers achieve strong Indic coverage but have higher international fertility, while some smaller tokenizers remain competitive on Indic text but are substantially less efficient internationally.

Sphota-Kosh explores a different balance. Starting from an existing multilingual tokenizer, we pruned its original vocabulary and added merges learned from native-script Indic text. This reduced fertility across all 14 Indic languages relative to the starting tokenizer. Its 14-Indic mean of 2.208 comes within approximately 1.5\% of EKA-1's 2.175, while using approximately 44\% fewer vocabulary entries. It also achieves lower Indic fertility than Gnani and Sarvam, as well as Lumma and NandiBERT.

These gains come with little change in international tokenization. Sphota-Kosh remains within 1.4\% of Mistral-Nemo in every language in the 10-International group, and its mean is close to both Mistral-Nemo and Gnani. Its code tokenization is identical to Mistral-Nemo in our evaluation. It also uses standard byte-level BPE without a separate text transformation and produces no observed round-trip failures.

The smaller vocabulary also reduces the parameter cost of the embedding and output layers. At an embedding width of 1,024, a 144K vocabulary requires approximately 121M fewer tied embedding/output-head weights than a 262,144-entry vocabulary.

Taken together, these results show that improving Indic tokenization does not require accepting the substantial international fertility penalties seen in several alternatives. Sphota-Kosh offers a strong balance of Indic coverage, international efficiency and vocabulary size for smaller multilingual models.

\paragraph{Scope and limitations}
Our experiments measure tokenization efficiency, fidelity, and tokenizer runtime, rather than downstream language-model quality or end-to-end serving latency. Fertility based on whitespace-delimited words should be interpreted within a language rather than compared directly across scripts. The control sweeps in Appendix~\ref{app:controls} use FLORES-200 dev, whereas the main reported results use devtest.

\FloatBarrier
\appendix
\section{Controls and Settings}
\label{app:controls}
\renewcommand{\thefigure}{A.\arabic{figure}}
\renewcommand{\thetable}{A.\arabic{table}}
\setcounter{figure}{0}
\setcounter{table}{0}
We examine whether the gains arise from merge allocation, training data, or vocabulary size (Figure~\ref{fig:controls}). We changed one factor at a time on FLORES-200 dev, keeping the trimmed base and Sinhala cache fixed. We call the setting with the lowest mean 14-Indic fertility the sweep winner. This is a development-set criterion, and it can favor a different setting from the one we used for Sphota-Kosh.

\begin{figure}[!htbp]
\centering
\includegraphics[width=0.99\linewidth]{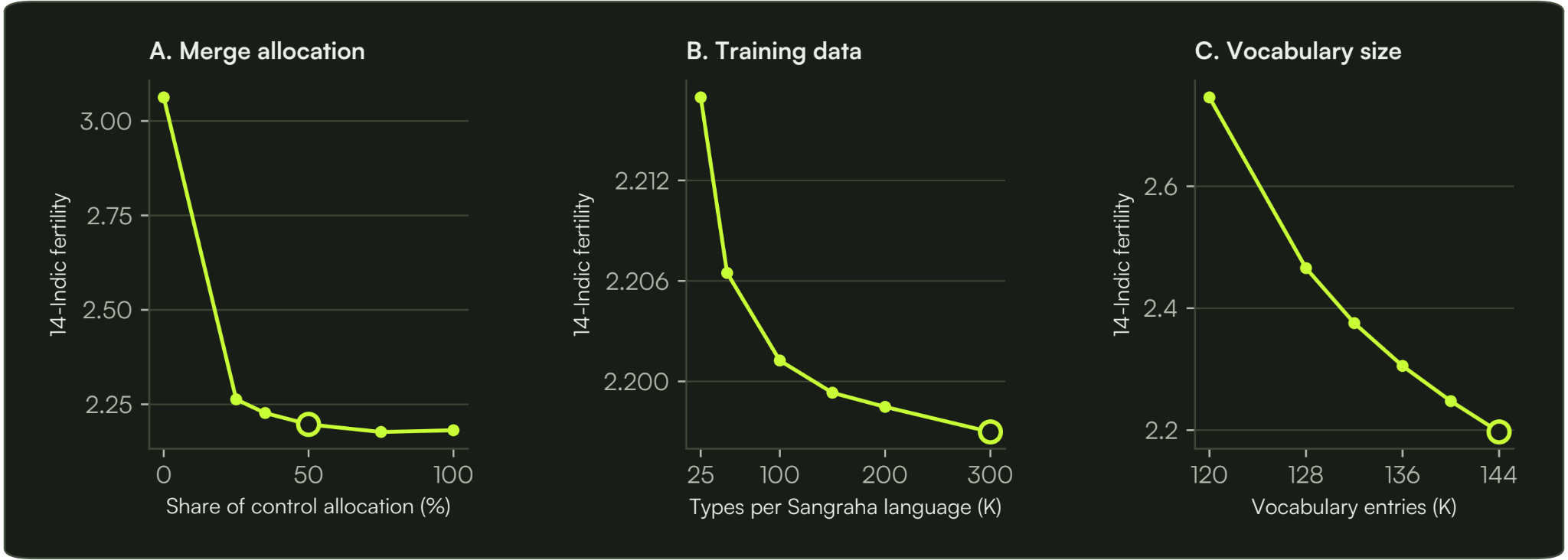}
\caption{We isolate allocation, training data and vocabulary size to see which change gives the largest fertility gain. The steepest changes come from reallocating merges or adding vocabulary entries; keeping more types from the same corpus has a smaller effect. Rings mark Sphota-Kosh's settings. A diamond marks the sweep winner when it differs from Sphota-Kosh. Each panel has its own vertical scale.}
\label{fig:controls}
\end{figure}
\newpage
\renewcommand{\arraystretch}{0.94}
\subsection{Merge allocation}
We held the data and total merge count fixed. The percentage is how far we moved from the concentrated quota plan toward the broader plan, not the share of merges assigned to any language.

\begin{table}[H]
\centering
\caption{Merge-allocation sweep on FLORES-200 dev. Kosh denotes Sphota-Kosh.}
\label{tab:allocation-control}
\small
\setlength{\tabcolsep}{4pt}
\begin{tabularx}{\linewidth}{@{}lrrXl@{}}
\toprule
\textbf{Control} & \textbf{New merges} & \textbf{14-Indic} & \textbf{What this setting shows} & \textbf{Selection} \\
\midrule
0\% & 31,981 & 3.062 & Concentrated endpoint; highest mean. &  \\
25\% & 31,981 & 2.263 & First redistribution yields the largest drop &  \\
35\% & 31,981 & 2.227 & Fertility continues to fall toward the midpoint &  \\
50\% & 31,981 & 2.197 & Midpoint & Kosh \\
75\% & 31,981 & 2.177 & Lowest 14-Indic mean & Dev winner \\
100\% & 31,981 & 2.181 & The broadest split gives back a small gain &  \\
\bottomrule
\end{tabularx}
\end{table}

The 75\% setting won on the development average (Table~\ref{tab:allocation-control}). Sphota-Kosh uses the midpoint; shifting further helped Odia and Sinhala but made Tamil and Telugu less compact.
\FloatBarrier
\subsection{Training data}
We held vocabulary size and quotas fixed and retained the most frequent Sangraha sequence types. Mass retained is the share of weighted multi-token occurrences kept; the Sinhala cache stayed fixed.

\begin{table}[H]
\centering
\caption{Sequence-retention sweep on FLORES-200 dev.}
\label{tab:training-control}
\small
\setlength{\tabcolsep}{4pt}
\begin{tabularx}{\linewidth}{@{}lrrXl@{}}
\toprule
\textbf{Types} & \textbf{Mass Retained} & \textbf{14-Indic} & \textbf{What this setting shows} & \textbf{Selection} \\
\midrule
25K & 80.4\% & 2.217 & Most frequent types only; highest mean &  \\
50K & 85.7\% & 2.206 & Doubling the retention gives the largest drop &  \\
100K & 89.6\% & 2.201 & Another gain, smaller than the first &  \\
150K & 91.4\% & 2.199 & Intermediate cutoff with a modest gain &  \\
200K & 92.5\% & 2.198 & Near the winner with a shorter frequency tail &  \\
300K & 93.8\% & 2.197 & Deepest frequency cutoff; lowest mean & Winner; Kosh \\
\bottomrule
\end{tabularx}
\end{table}

The 300K setting won (Table~\ref{tab:training-control}). The 200K setting came close, so retaining the rarer types brought a small additional gain on this corpus.
\FloatBarrier
\subsection{Vocabulary size}
We kept the training data and base vocabulary fixed and scaled each language's merge quota proportionally as the cap changed.

\begin{table}[H]
\centering
\caption{Vocabulary-budget sweep on FLORES-200 dev.}
\label{tab:vocab-control}
\small
\setlength{\tabcolsep}{4pt}
\begin{tabularx}{\linewidth}{@{}lrrXl@{}}
\toprule
\textbf{Vocabulary} & \textbf{New merges} & \textbf{14-Indic} & \textbf{What this setting shows} & \textbf{Selection} \\
\midrule
120K & 7,981 & 2.746 & Smallest table and fewest new merges &  \\
128K & 15,981 & 2.466 & Improves fertility while staying below Nemo's size &  \\
132K & 19,981 & 2.376 & Just above Nemo's size, with another fertility gain &  \\
136K & 23,981 & 2.305 & Intermediate cap; still above Sphota-Kosh's fertility &  \\
140K & 27,981 & 2.248 & Closest smaller alternative to Sphota-Kosh &  \\
144K & 31,981 & 2.197 & Full size cap; lowest mean & Winner; Kosh \\
\bottomrule
\end{tabularx}
\end{table}

The 144K setting won on fertility (Table~\ref{tab:vocab-control}). Smaller settings use fewer embedding weights, so the fertility winner is not the smallest model option.
\FloatBarrier
\end{document}